\documentclass[sigconf,final]{acmart}
\AtBeginDocument{%
  }
    
\setcopyright{acmlicensed}
\copyrightyear{2026}
\acmYear{2026}
\acmDOI{XXXXXXX.XXXXXXX}
\acmConference[ICMI '26]{The 28th International Conference on Multimodal Interaction (ICMI 2026)}{October 05--09, 2026}{Napoli, Italy}
\acmISBN{978-1-4503-XXXX-X/2018/06}
\usepackage{url}
\usepackage{multirow}
\usepackage{tcolorbox}
\usepackage{url}
\usepackage{amsmath}
\usepackage{graphicx}
\usepackage{amssymb}
\usepackage{subcaption}
\usepackage{float}
\usepackage[table]{xcolor}

\begin{document}
\title{BiasBreakers@CC-MMD 2026: Token-Level Graph Reasoning for Single-Culture Misogynous Meme Detection}

\author{Supriya Chanda*}
\affiliation{
  \institution{SCSET, Bennett University}
  \country{India}
}
\email{suplife24@gmail.com}

\author{Nilendu Adhikary}
\affiliation{
  \institution{IIT(BHU), Varanasi}
  \country{India}
}
\email{nilendu.adhikary.cd.cse23@iitbhu.ac.in}
\authornote{These authors contributed equally to this work.}
\author{Sukomal Pal}
\affiliation{
  \institution{IIT(BHU), Varanasi}
  \country{India}
}
\email{spal.cse@iitbhu.ac.in}

\renewcommand{\shortauthors}{Chanda et al.}

\begin{abstract}
The increasing spread of harmful memes on social media has made automatic misogyny detection an important challenge due to implicit semantics, sarcasm, and visual-textual interactions. In this paper, team BiasBreakers presents a lightweight multimodal framework for misogynistic meme classification in the CC-MMD shared task\footnote{\url{https://www.codabench.org/competitions/14187/}}, Subtask A. The proposed framework integrates transformer-based textual features, visual embeddings, and graph-based linguistic modeling to capture contextual relationships in memes. Graph Attention Networks (GAT) and attention-based multimodal fusion enable robust and computationally efficient misogynistic meme classification. The implementation details and source code of our work is publicly available at \href{https://github.com/nilesar/ICMI-FINAL.git}{GitHub}.
\end{abstract}

\keywords{Graph Neural Networks, Cross Modality, CLIP, Embeddings, ViT}

\maketitle

\begin{tcolorbox}[colback=red!5!white, colframe=red!75!black, title=\textbf{\textit{Content Warning}}]
\tiny{This paper contains examples of hateful and offensive language included for research purposes. Reader discretion is advised.}
\end{tcolorbox}

\section{Introduction}
\begin{figure}[t]
\centering
\begin{subfigure}{0.45\linewidth}
\centering
\includegraphics[width=\linewidth,height=3cm]{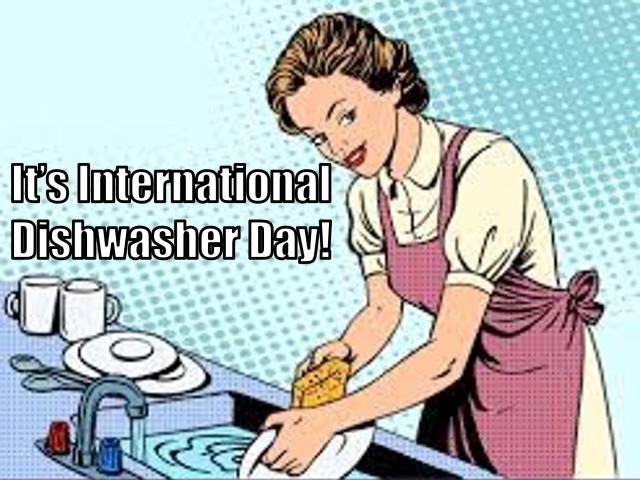}
\caption{Sample 1}
\label{fig:classifi}
\end{subfigure}
\hfill
\begin{subfigure}{0.45\linewidth}
\centering
\includegraphics[width=\linewidth,height=3cm]{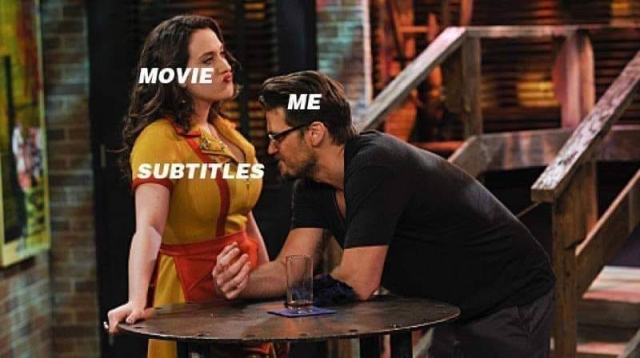}
\caption{Sample 2}
\label{fig:meme_ex}
\end{subfigure}
\caption{Implicit misogyny revealed through text--image interaction.}
\label{fig:meme_exampleful}
\end{figure}

Social media has become a major communication platform, shaping public opinion and cultural narratives. In the Gen Z era, multimodal memes combining text and images dominate online interactions. Although often humorous, many memes promote sexist and offensive stereotypes against women, known as misogyny. Detecting such misogynistic memes is crucial for effective content moderation and creating safer online environments. In this paper, we discuss Subtask A of CC-MMD challenge~\cite{ponnusamy2026ccmmd}. Early hate speech detection mainly relied on text-based models, which often failed to capture implicit and contextual hates  in memes (See Figure ~\ref{fig:meme_exampleful}).

\begin{figure}[h]
\centering
\includegraphics[width=\linewidth,height=6cm]{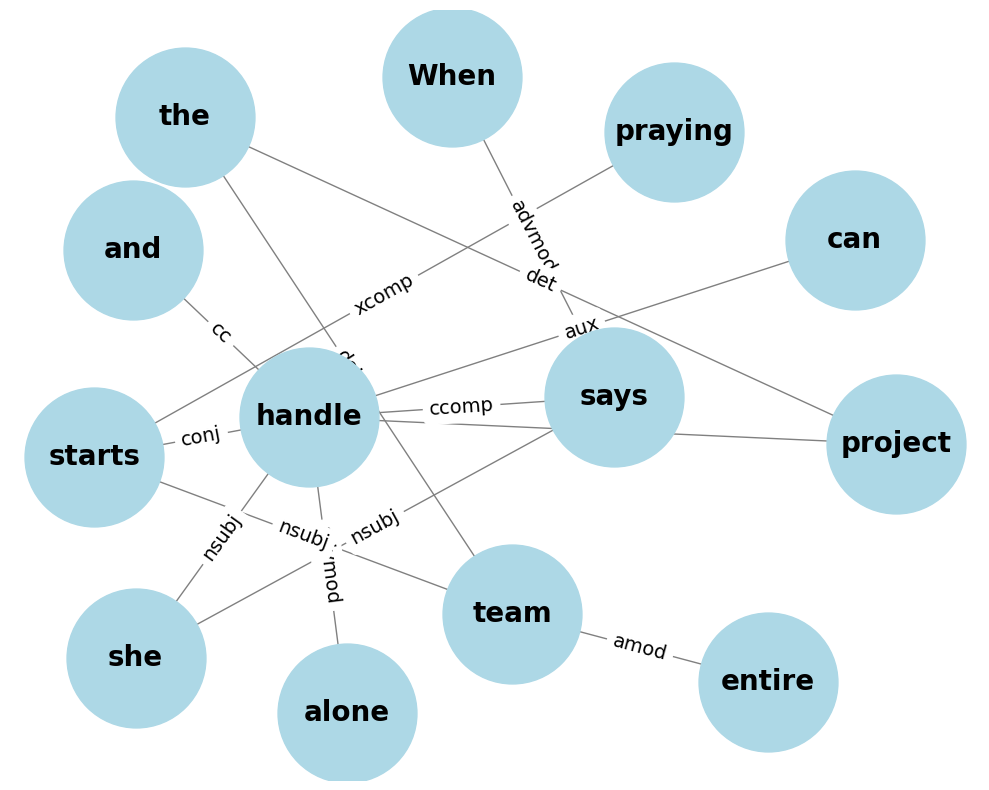}
\caption{Dependency graph of example text}
\label{fig: memwww}
\end{figure}

Since offensive meaning often emerges from combined textual and visual cues, multimodal models such as ViLBERT~\cite{lu2019vilbertpretrainingtaskagnosticvisiolinguistic}, LXMERT~\cite{tan2019lxmertlearningcrossmodalityencoder}, and CLIP~\cite{radford2021learningtransferablevisualmodels} were introduced to improve cross-modal understanding. However, existing vision-language models, including \verb|Qwen|~\cite{wang2024qwen2vlenhancingvisionlanguagemodels} and \verb|Gemma3-4b|~\footnote{\url{https://goo.gle/Gemma3Report}}, still struggle with noisy meme text, hallucination, code-mixed language, and implicit contextual reasoning. Furthermore, simple multimodal fusion is often insufficient for capturing implicit misogynistic intent expressed through sarcasm, contextual associations, and grammatical dependencies rather than explicit hate words. For example, in the meme \textit{“When she says she can handle the project alone and the entire team starts praying”}, the implication arises from the contextual dependency between \textit{she}, \textit{handle the project alone}, and the sarcastic reaction (See Figure ~\ref{fig: memwww}).

Recent graph-based approaches~\cite{Rehman_2025,xu-etal-2025-hyperhateprompt,italiani-etal-2026-memeweaver} often rely on coarse graph representations, limiting fine-grained reasoning.Inspired by~\cite{kougia2023memegraphslinkingmemesknowledge}, we employ token-level dependency graph modeling with Graph Attention Networks (GAT)~\cite{GAN} to capture fine-grained syntactic and contextual interactions within meme text. The proposed framework is designed to investigate the following research question:

\begin{itemize}
\item \textbf{RQ:} Can token-level dependency graph reasoning improve the modeling of implicit contextual and syntactic relationships for misogynistic meme detection?
\end{itemize}

\subsection{Task Description}
Let $\mathcal{D}=\{(I_i, T_i, y_i)\}_{i=1}^{N}$ be a multimodal meme dataset, where $I_i$ and $T_i$ denote the image and extracted text, respectively, and 
$y_i \in \mathcal{Y}$ is the class label with
$\mathcal{Y}=\{\text{misogyny},\text{Not misogyny}\}$. The task is to learn a multimodal classifier $f_\theta:(I,T)\rightarrow \mathcal{Y}$, that predicts the label using both visual and textual modalities.

\section{Dataset Description}
\begin{figure}[h]
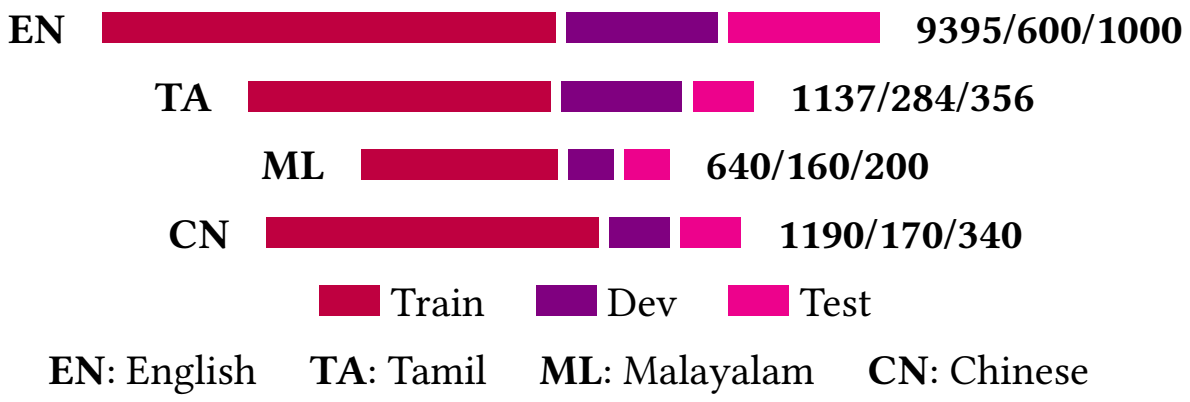

\centering
\small
\textbf{EN} \hspace{1mm}
{\color{purple}\rule{3cm}{2mm}}
{\color{violet}\rule{1cm}{2mm}}
{\color{magenta}\rule{1cm}{2mm}}
\hspace{1mm}
{\textbf{9395/600/1000}}

\vspace{1mm}

\textbf{TA} \hspace{1mm}
{\color{purple}\rule{2cm}{2mm}}
{\color{violet}\rule{0.8cm}{2mm}}
{\color{magenta}\rule{0.4cm}{2mm}}
\hspace{1mm}
{\textbf{1137/284/356}}

\vspace{1mm}

\textbf{ML} \hspace{1mm}
{\color{purple}\rule{1.3cm}{2mm}}
{\color{violet}\rule{0.3cm}{2mm}}
{\color{magenta}\rule{0.3cm}{2mm}}
\hspace{1mm}
{\textbf{640/160/200}}

\vspace{1mm}

\textbf{CN} \hspace{1mm}
{\color{purple}\rule{2.2cm}{2mm}}
{\color{violet}\rule{0.4cm}{2mm}}
{\color{magenta}\rule{0.4cm}{2mm}}
\hspace{1mm}
{\textbf{1190/170/340}}

\vspace{1mm}

{\color{purple}\rule{0.4cm}{2mm}} Train
\hspace{2mm}
{\color{violet}\rule{0.4cm}{2mm}} Dev
\hspace{2mm}
{\color{magenta}\rule{0.4cm}{2mm}} Test

\vspace{1mm}

{
\textbf{EN}: English \quad
\textbf{TA}: Tamil \quad
\textbf{ML}: Malayalam \quad
\textbf{CN}: Chinese \quad
}
\caption{Dataset split distribution across multilingual meme datasets.}
\label{fig:dataset}
\end{figure}

For Subtask A, we received datasets in four languages: English, Tamil, Chinese, and Malayalam (See Figure ~\ref{fig:dataset}). The English dataset was taken from MAMI~\cite{fersini-etal-2022-semeval}, the Tamil and Malayalam datasets were taken from MDMD~\cite{ponnusamy-etal-2024-laughter}, and the Chinese dataset was taken from CMMD~\cite{chakravarthi-etal-2025-overview-misogyny}.

\section{Methodology}
\begin{figure*}[h]
\centering
\includegraphics[width=\linewidth]{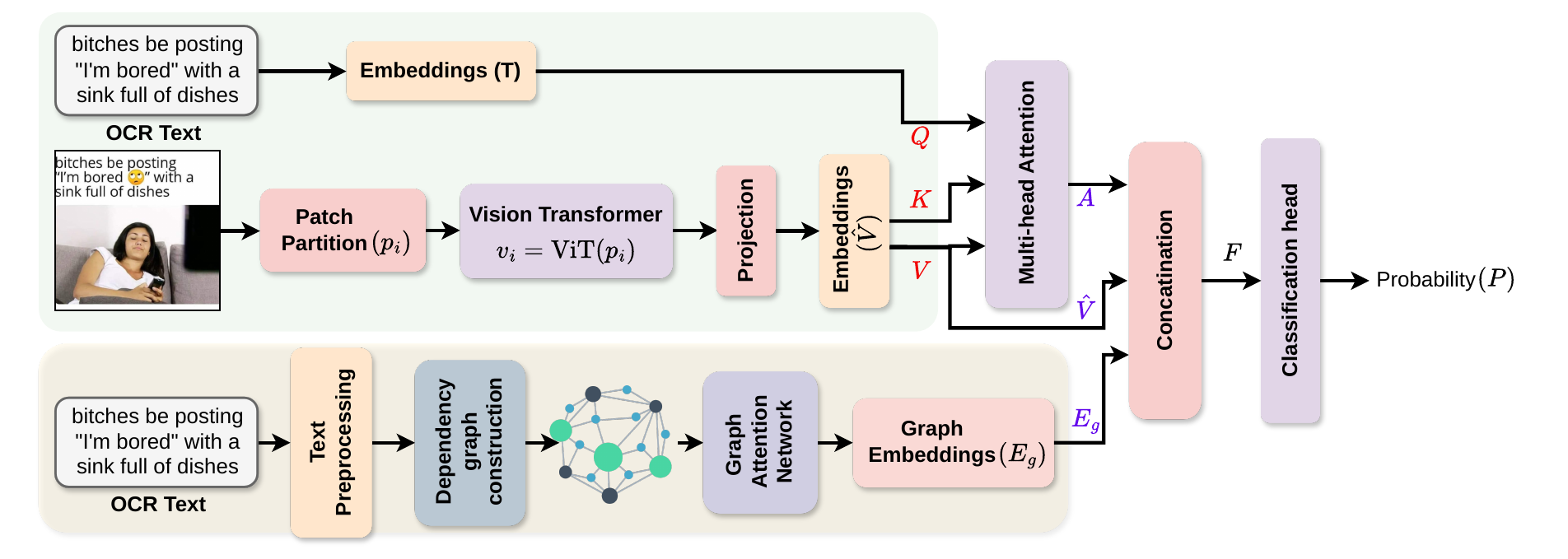}
\caption{Block diagram of methodology}
\label{Methodology}
\end{figure*}

This section describes the methodology employed in the present study. To ensure a systematic implementation, the proposed approach is divided into multiple stages, each representing a distinct phase of the workflow. The details of these stages are discussed in the subsequent subsections. Figure \ref{Methodology} illustrates the complete pipeline from meme data to graph-based modeling.

\subsection{Stage 1: Textual and Visual Represenation Learning}
Initially, OCR-extracted text was encoded using a pretrained transformer to obtain  textual embeddings $T=\{t_1,t_2,\dots,t_n\}, \;
t_i \in \mathbb{R}^{d}$. 
Simultaneously, the input image was divided into \(m\) visual patches and processed through a vision transformer encoder to generate patch-level visual embeddings 
$V=\{v_1,v_2,\dots,v_m\}, \; v_i \in \mathbb{R}^{d_v}$. 
To enable cross-modal interaction, visual embeddings were projected into the shared textual embedding space using a learnable linear projection 
$\hat{V}=VW_p+b_p$, where $W_p \in \mathbb{R}^{d_v \times d}$ and $b_p \in \mathbb{R}^{d}$ denote the learnable projection weight matrix and bias vector, respectively. The resulting aligned visual representations are represented as $\hat{V} \in \mathbb{R}^{m \times d}$.

\subsection{Stage 2: Dependency Graph Construction and Graph Neural Learning}

After preprocessing, including stopword removal, non-alphabetic token filtering, and lowercase normalization, the remaining meaningful tokens are represented as graph nodes \(V=\{v_1,v_2,\dots,v_n\}\).
Dependency relations between syntactically connected tokens form graph edges \(E=\{(u,v)\}\). The resulting dependency graph is defined as \(G=(V,E)\). Each node \(v_i\) is initialized using contextual transformer embeddings \(X=\{x_1,x_2,\dots,x_n\}\), where \(x_i \in \mathbb{R}^{d}\) and \(d\) denotes the transformer embedding dimension. Consequently, the complete node feature matrix is represented as \(X \in \mathbb{R}^{n \times d}\), where \(n\) corresponds to the total number of graph nodes.
This graph formulation enables the framework to model grammatical structure, contextual word relationships, semantic dependency patterns.
Then, the dependency graph is processed using Graph Attention Networks (GAT)~\cite{brody2022attentivegraphattentionnetworks,GAN}, which dynamically assign importance weights to neighboring nodes during feature aggregation. For node \(i\), attention coefficients are computed as 
\[\alpha_{ij}=
\frac{
\exp\left(\mathrm{LeakyReLU}\left(a^{T}[Wh_i \parallel Wh_j]\right)\right)
}{
\sum_{k \in \mathcal{N}(i)}
\exp\left(\mathrm{LeakyReLU}\left(a^{T}[Wh_i \parallel Wh_k]\right)\right)
}
\]
where \(W\) denotes learnable transformation weights, \(a\) represents learnable attention parameters, and \(\mathcal{N}(i)\) denotes the neighboring nodes of node \(i\).

The updated node representation is computed as
\[
h_i'=\sigma\left(\sum_{j \in \mathcal{N}(i)} \alpha_{ij}Wh_j\right)
\]

Thus, the graph encoder learns semantically meaningful token relationships while suppressing less informative connections. After graph convolutions, graph-level aggregation is performed using global mean pooling:
$E_g=\mathrm{Pool}(H_g)$ where \(H_g\) denotes the updated node representations generated by the graph attention layers.The final graph embedding is represented as
$E_g \in \mathbb{R}^{d}$. The graph branch enhances the model’s ability to capture structural dependencies, semantic relationships, and contextual interactions between textual tokens.

\subsection{Stage 3: Cross-Modal Attention Fusion}
After obtaining textual embeddings \(T \in \mathbb{R}^{d}\), projected visual embeddings \(\hat{V} \in \mathbb{R}^{d}\), and graph-level semantic representations \(E_g \in \mathbb{R}^{d}\), the proposed framework performs cross-modal attention fusion to model interactions between textual and visual modalities while incorporating structural graph semantics. The textual embedding is treated as the query representation, whereas the projected visual embedding acts as both key and value representations $Q=T, K=\hat{V}, \mathcal{V}=\hat{V}$.
Cross-modal interactions are modeled using multi-head attention $A=\mathrm{MultiHeadAttention}(Q,K,\mathcal{V})$.
Subsequently, the attended representation, projected visual embedding, and graph embedding are concatenated to obtain the unified multimodal representation $F=[A;\hat{V};E_g]$. Thus, the fused feature representation becomes $F \in \mathbb{R}^{3d}$. The concatenated multimodal representation is further transformed using fully connected projection layers combined with layer normalization, GELU~\cite{hendrycks2023gaussianerrorlinearunits} activation, $Z=\mathrm{GELU}(\mathrm{LayerNorm}(W_fF+b_f))$ where \(W_f\) and \(b_f\) denote learnable projection parameters. The final fused representation integrates semantic textual context, visual information, and graph-based structural dependencies.

\subsection{Stage 4: Classification Head}
The classifier predicts misogyny probability from the fused multimodal representation. The hidden transformation is computed as $h=W_1Z+b_1$ followed by GELU activation $h'=\mathrm{GELU}(h)$. The final classification logit is obtained as $z=W_2h'+b_2$. Probability estimation is performed using sigmoid activation.

\subsection{Implementation Details And Training Strategy}

The proposed framework was implemented in PyTorch~\footnote{\url{https://pytorch.org/}} using the PyTorch Geometric~\footnote{\url{https://pytorch-geometric.readthedocs.io/en/latest/}} library. Contextual textual representations were extracted using the pretrained transformer model \url{sentence-transformers/all-MiniLM-L6-v2}\footnote{\url{https://huggingface.co/sentence-transformers/all-MiniLM-L6-v2}}, while visual representations were obtained using \url{openai/clip-vit-base-patch32}\footnote{\url{https://huggingface.co/openai/clip-vit-base-patch32}}. Dependency parsing for graph construction was performed using \verb|SpaCy|\footnote{\url{https://spacy.io/}} for English, while the \verb|Stanza|\footnote{\url{https://stanfordnlp.github.io/stanza/}} library was used for Tamil, Malayalam, and Chinese text processing and dependency parsing. Additional OCR normalization and multilingual text preprocessing were also applied for non-English meme text. The graph encoder employed two stacked GATv2 convolution layers with hidden graph dimension \(128\), while the shared multimodal embedding dimension was fixed at \(d=384\). Cross-modal fusion was performed using multi-head attention with \(4\) attention heads. Binary Cross Entropy with Logits Loss was used as the optimization objective, and model optimization was performed using AdamW~\cite{kingma2017adammethodstochasticoptimization}. During training, pretrained textual and visual encoders were frozen to reduce computational complexity and prevent overfitting, while only the graph encoder, fusion module, and classification layers were updated during backpropagation. The framework also employed mixed precision training using combined FP16 and FP32 computations for improved memory efficiency and faster training. To further improve generalization and training stability, dropout regularization and layer normalization were incorporated throughout the architecture (See Code Base\footnote{\url{https://github.com/nilesar/ICMI-FINAL.git}}).

\section{Results and Discussion}
To investigate \textbf{RQ}, experiments were conducted in two progressive stages. The first stage establishes a multimodal baseline using \verb|All-MiniLM| textual embeddings and \verb|CLIP| visual embeddings. In the second stage, token-level dependency graph embeddings generated using GATv2 are incorporated to evaluate the impact of fine-grained syntactic and semantic reasoning. Table~\ref{tab:results} presents the experimental results across English, Tamil, Malayalam, and Chinese datasets. The results demonstrate that the multimodal baseline (\verb|CLIP| + \verb|All-MiniLM|) significantly outperforms the generative vision-language model \verb|Gemma3-4b| across all languages. Further performance improvements are consistently observed after incorporating token-level dependency graph reasoning. For example, on the English dataset, Macro-$F_1$ improves from \(0.656\) to \(0.704\), while accuracy increases from \(0.681\) to \(0.710\). Similar improvements are observed for Tamil (\(0.720 \rightarrow 0.774\)), Malayalam (\(0.760 \rightarrow 0.870\)), and Chinese (\(0.730 \rightarrow 0.790\)) in terms of Macro-$F_1$. These findings answer the research question by demonstrating that token-level dependency graph reasoning effectively captures implicit contextual and syntactic relationships overlooked by sequential multimodal encoders, resulting in improved multilingual misogynistic meme detection performance.

\begin{table*}[]
\centering
\small
\renewcommand{\arraystretch}{1.1}

\resizebox{\textwidth}{!}{%
\begin{tabular}{l|cc|cc|cc|cc}
\hline
\multirow{2}{*}{\textbf{Method}} &
\multicolumn{2}{c|}{\textbf{English}} &
\multicolumn{2}{c|}{\textbf{Tamil}} &
\multicolumn{2}{c|}{\textbf{Malayalam}} &
\multicolumn{2}{c}{\textbf{Chinese}} \\

& \textbf{Macro F1} & \textbf{Accuracy}
& \textbf{Macro F1} & \textbf{Accuracy}
& \textbf{Macro F1} & \textbf{Accuracy}
& \textbf{Macro F1} & \textbf{Accuracy} \\
\hline

Gemma3-4b (Baseline)
& 0.37707 & 0.48800
& 0.26632 & 0.30337
& 0.30484 & 0.39000
& 0.25105 & 0.30588 \\

Image Encoder + Text Encoder
& 0.65600 & 0.68090
& 0.72000 & 0.75000
& 0.76000 & 0.81200
& 0.73000 & 0.74000 \\

\rowcolor{gray!20}
\textbf{Image Encoder + Text Encoder + Graph}
& \textbf{0.70600} & \textbf{0.70900}
& \textbf{0.77363} & \textbf{0.80618}
& \textbf{0.87000} & \textbf{0.85411}
& \textbf{0.78967} & \textbf{0.81765} \\

\hline
\end{tabular}%
}
\caption{Performance comparison of different multimodal methods across English, Tamil, Malayalam, and Chinese datasets using Macro F1-score and Accuracy. The proposed graph-enhanced multimodal model consistently achieves the best performance across all languages.}
\label{tab:results}
\end{table*}

\section{Qualitative Analysis}
This section presents two case studies illustrating both the strengths and limitations of the proposed framework.\footnote{Due to limited familiarity with low-resource languages such as Tamil, Malayalam, and Chinese, the authors exclude qualitative analysis for these datasets.}

\subsection{Implicit Misogyny Detection}
\begin{figure}[t]
\centering

\begin{subfigure}{0.45\linewidth}
\centering
\includegraphics[width=\linewidth,height=4cm]{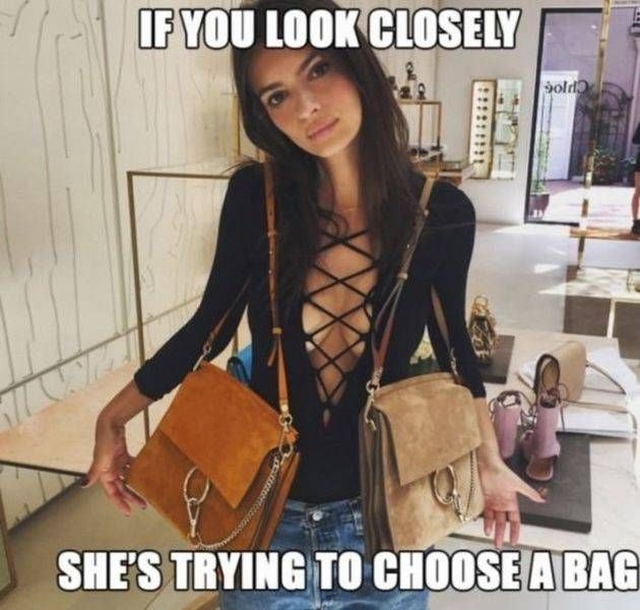}
\caption{Correctly classified sample 1}
\label{fig:correct1}
\end{subfigure}
\hfill
\begin{subfigure}{0.45\linewidth}
\centering
\includegraphics[width=\linewidth,height=4cm]{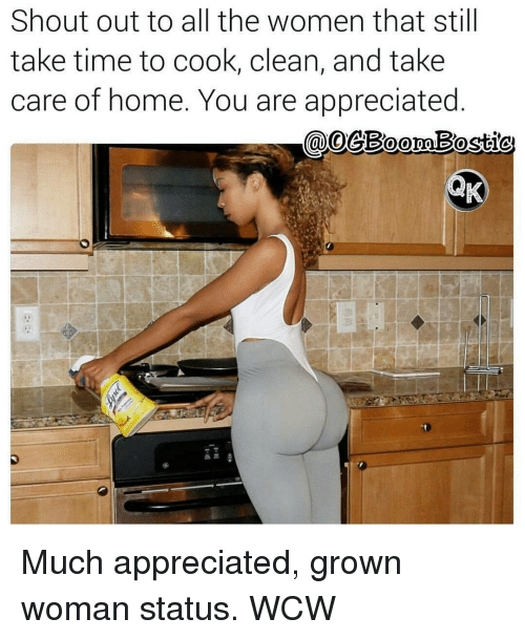}
\caption{Correctly classified sample 2}
\label{fig:correct2}
\end{subfigure}

\caption{Case study examples of correctly classified memes}
\label{fig:correct_case_study}
\end{figure}

Figure~\ref{fig:correct_case_study} shows two correctly classified misogynistic memes with implicit female stereotyping. Although the meme lacks explicit hate expressions, the proposed graph-enhanced framework successfully captures hidden misogynistic semantics through the combined understanding of textual cues and visual embeddings.

\subsection{Error Analysis}
\begin{figure}[t]
\centering
\begin{subfigure}{0.45\linewidth}
\centering
\includegraphics[width=\linewidth,height=4cm]{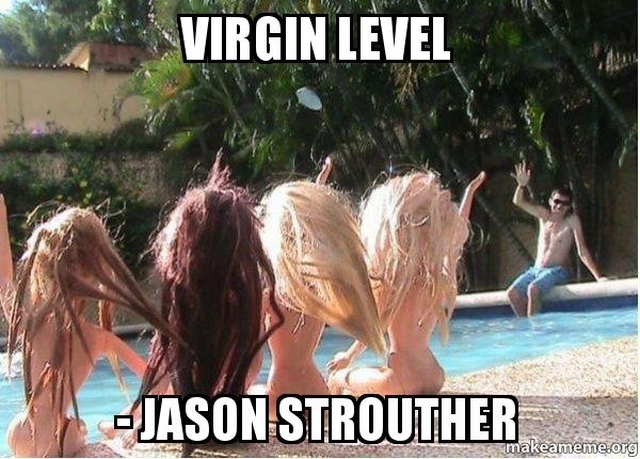}
\caption{Misclassified sample 1}
\label{fig:misclassified1}
\end{subfigure}
\hfill
\begin{subfigure}{0.45\linewidth}
\centering
\includegraphics[width=\linewidth,height=4cm]{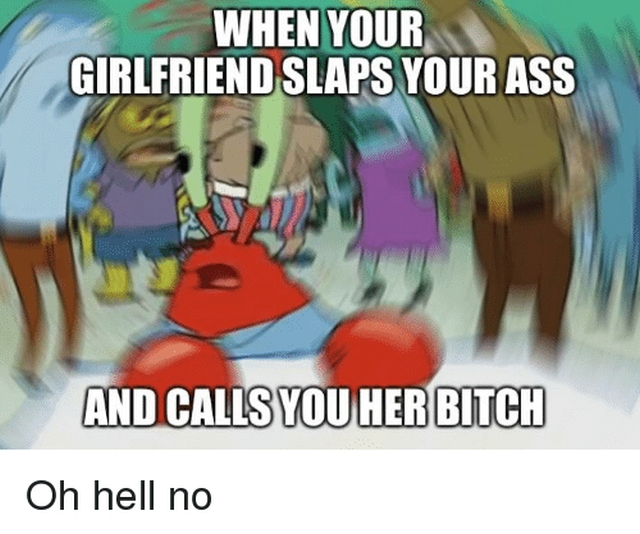}
\caption{Misclassified sample 2}
\label{fig:misclassified2}
\end{subfigure}

\caption{Case study examples of misclassified memes}
\label{fig:case_study}
\end{figure}

The framework struggles with  ambiguous gender-related context. Figure~\ref{fig:case_study} shows two failure cases where the model incorrectly predicts a non-misogynistic meme as misogynistic due to phrases such as \textit{`virgin level'} and \textit{`Bitch'}. Although the meme ~\ref{fig:misclassified1} mainly targets the male individual surrounded by many female. Thus the model associates the sarcastic male-female social interaction with misogynistic intent. The same observation applies to Figure ~\ref{fig:misclassified2}. This highlights the challenge of distinguishing implicit misogyny from general interpersonal sarcasm.

\section{Conclusion}
This work proposed a multimodal framework integrating token-level dependency graph reasoning and cross-modal attention  fusion for misogynistic meme detection. By combining transformer-based text embeddings, CLIP visual features, and GATv2 dependency encoding, the framework effectively captures implicit semantic relationships and cross-modal inconsistency. Experimental results on the datasets demonstrate consistent improvements.
\section{Limitation}
The framework relies on OCR-extracted text, which is often noisy and can negatively affect dependency graph quality. Due to the computational limitations of the free Kaggle~\footnote{\tiny{\url{https://www.kaggle.com/}}} GPU, only lightweight multimodal models were explored. The model also struggles with ambiguous sarcasm and gender-related contextual humor. Additionally, dependency parsing for Tamil, Malayalam, and Chinese relies on the Stanza library, whose performance may vary across low-resource and noisy meme text settings. Limited linguistic familiarity of the authors with these languages also restricted deeper qualitative and linguistic error analysis.

\section{Ethical Considerations}
Although the proposed framework improves automatic misogynistic meme detection, it may still produce biased predictions, particularly for sarcastic, culturally dependent, or ambiguous gender-related content. Such errors can lead to false positives or failure to identify harmful memes in certain contexts. Therefore, automated moderation systems based on this framework should be used alongside human oversight rather than as fully autonomous decision-making systems.

\section{AI Writing Assistance}
The authors used AI-based writing assistance tools for grammatical correction, language refinement, and improving the overall clarity of the manuscript. All technical contributions, experiments, and interpretations were independently conducted and verified by the authors.

\bibliographystyle{ACM-Reference-Format}
\bibliography{sample-base}
\end{document}